\documentclass{article}

\usepackage[preprint]{neurips_2026}
\makeatletter
\renewcommand{\@notice}{}
\makeatother

\usepackage[utf8]{inputenc}%
\usepackage[T1]{fontenc}%
\usepackage{hyperref}%
\usepackage{url}%
\usepackage{booktabs}%
\usepackage{amsfonts}%
\usepackage{nicefrac}%
\usepackage{microtype}%
\usepackage{xcolor}%
\usepackage{graphicx}
\usepackage{amsmath}
\usepackage{float}
\usepackage{amssymb}

\title{Universality in LLM representations}

\author{%
  Santiago Acevedo$^{1}$\thanks{Corresponding author: \texttt{santiagodanielacevedo@gmail.com}} \quad
  Giulio Biroli$^{2}$ \quad
  Alessandro Laio$^{1}$ \quad
  Marco Baroni$^{3}$ \\
  $^{1}$Scuola Internazionale Superiore di Studi Avanzati (SISSA), Trieste, Italy \\
  $^{2}$Laboratoire de Physique de l'\'Ecole normale sup\'erieure, ENS, Universit\'e PSL, CNRS, \\
  Sorbonne Universit\'e, Universit\'e Paris Cit\'e, F-75005 Paris, France \\
  $^{3}$Catalan Institute of Research and Advanced Studies (ICREA) and \\
  Universitat Pompeu Fabra (UPF), Barcelona, Spain \\
}

\begin{document}

\maketitle

\begin{abstract}
It was recently observed that the inner representations of LLMs processing inputs in semantic correspondence, such as translations, develop a similar neighborhood structure, namely, they become ``locally aligned''. 
However, we still lack an understanding of what information drives the observed convergence between such semantically equivalent representations. 
Under the \textbf{Renormalization Group} framework from Statistical Mechanics, we decompose the neural activity of LLMs into different length scales along the token axis, finding that the representation similarity between translations is consistent with the mathematical structure of large-scale universality in physics: LLM neural activity from intermediate layers shows strong signatures of scale invariance,
and the information shared between translated sentences is encoded in large-scale patterns of neural activity that extend across many tokens.
By describing inner LLM representations as critical systems from Statistical Mechanics, our findings open new perspectives on the encoding of meaning in \textit{machines}, and possibly \textit{minds} and \textit{brains}.
\end{abstract}

\section{Introduction}
A growing body of research shows that neural networks develop partially shared representational structures across architectures, training objectives, and data modalities. 
Such similarities have been observed between different networks processing the same inputs~\citep{moschella2023relative, cannistraci2024bricks, maiorca2023latent}, as well as between representations of semantically related inputs across modalities. For example, image–caption pairs~\citep{platonic,he2025seeing}, where images can be processed by image-only models and captions can be processed by text-only models, and across languages, such as in translations~\citep{Ace26SynSem,Ace26-a}.

This convergence, popularized as the “Platonic Representation Hypothesis”, can be measured by comparing the local neighborhoods of data points in each representation space, where semantically related data points share part of their neighbors. 
Notably, representational alignment does not only occur between deep learning algorithms: there is increasing evidence that it is also measurable between brain activity and LLMs using learned linear mappings~\citep{Sch21,goldstein2022shared,Cau22Brain,Doerig2025}, where better-performing models tend to display higher alignment with brain activity, and human semantic comprehension metrics correlate with the quality of the LLM-to-brain linear mapping~\citep{Cau22}. 

The current literature on representational convergence lacks, however, a general framework to describe the manner in which two representations are expected to share information, i.e., what specific properties can be expected to be shared, and what others should be specific of an architecture, a data domain, etc. 
Our work directly addresses this gap, focusing in particular on cross-lingual representation similarity.

\subsection{A framework for representational similarity}
Motivated by the fact that sets of translated sentences correspond to sets of different variables (letters, symbols) combined with different \textit{local} rules (syntax) that \textit{globally} convey the same meaning, we connect their representation similarity phenomenology with the Renormalization Group (RG) from Statistical Mechanics~\citep{Car96}.
RG describes physical systems at different length scales, characterizing, among other things, how completely different systems at the \textit{microscopic} scale can have equal \textit{macroscopic} or \textit{large-scale} behavior. 
Leveraging established results from the so-called \textit{universality classes} from physics which we introduce below, we show what large-scale properties of neural activity in deep networks can be expected to converge across translations, such as the \textit{critical exponents} in intermediate layers, for which we give two examples. Furthermore, by decomposing the activity of each neuron into a collection of patterns involving progressively larger amount of token positions, we provide a scale-dependent characterization of cross-lingual representational convergence, showing that it is concentrated on large-scale patterns of neural activity.
We provide next a brief introduction to RG adapted to the context of LLM representations.

\begin{figure}[t!]
    \centering
    \includegraphics[width=\linewidth]{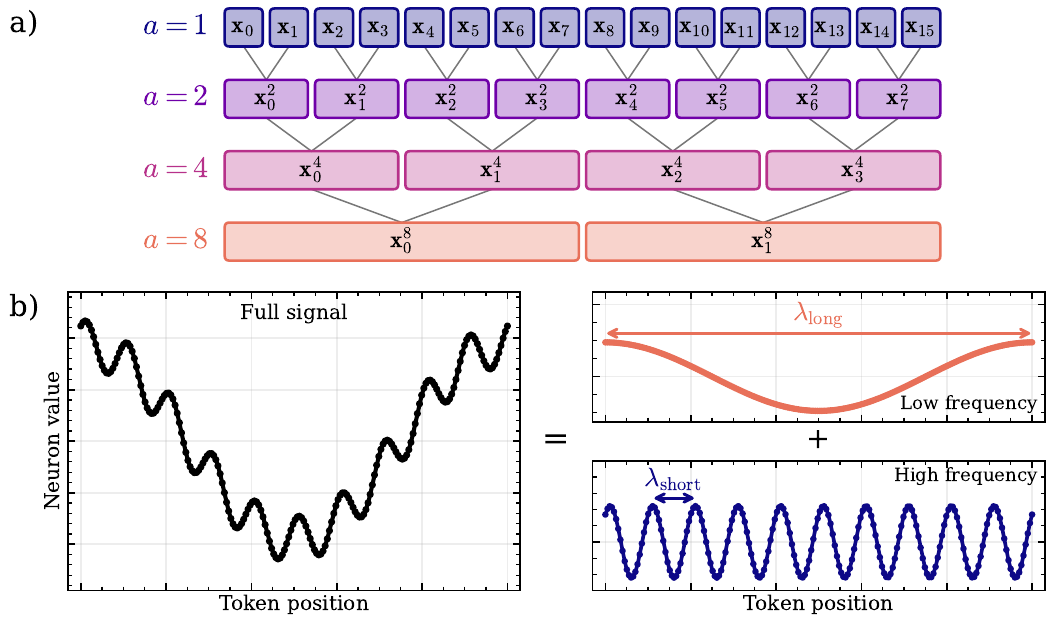}
    \caption{
    \textbf{Mathematical tools.}
    a): Standard coarse-graining scheme defined by a parameter $a$ counting how many contiguous tokens are being averaged at each coarse-graining step. 
    Different values of $a$ change the \textit{resolution} of the representation along the token axis.
    b): Cartoon of a single-neuron activity in an LLM, decomposed into regular waves of different frequencies.
    }
    \label{fig:schemes}
\end{figure}

\subsubsection{The Renormalization Group in Language Representations} 
Qualitatively, the RG framework describes systems at progressively larger \textit{length scales}. 
We will introduce the two canonical ways to do so, working in both \textit{position space} and in \textit{frequency space}, since each one of them provides different insights on the multi-scale structure of language representations.

\paragraph{The RG transformation (``Coarse graining'').}

Along the token axis of LLMs, there is a minimum \textit{resolution} or \textit{length-scale}, $a=1$, fixed by tokenization, that determines the individual building blocks of neural activity.
The canonical RG transformation or coarse graining in position space corresponds here to taking local averages of token positions, thus generating new representations at a coarser resolution that remove information about the local averaged environment. Fig.~\ref{fig:schemes}a shows this protocol applied along the token axis of LLM representations.

\paragraph{Frequency-space RG.}
Working in frequency space here means describing the neural activity of each individual neuron along the token axis as a superposition of waves of different frequencies. This allows us to disentangle patterns of neural activity of different length scales, and quantify the cross-lingual similarity of patterns at different length scales.
Qualitatively, each frequency mode corresponds to a wave of frequency $k$, and encodes patterns of neural activity present at a length scale of the system given by its associated wavelength $\lambda_k = 2T / k$, where $T$ is the total number of tokens.
This can be observed in Fig.~\ref{fig:schemes}b, which sketches a neural signal having two components with two very different frequencies. 
The low-frequency pattern can only take place as a \textit{collective} and coordinated fluctuation of the neuron value across all the token positions inside the $\lambda_{\text{long}}$ window, whereas the high-frequency pattern involves a comparatively smaller number of token positions $\lambda_{\text{short}}$ per wave cycle.
Technical details are presented in Sec.~\ref{sec:DCT}. 

\paragraph{RG fixed points and universality.}

\begin{figure}
    \centering
    \includegraphics[width=0.7\linewidth]{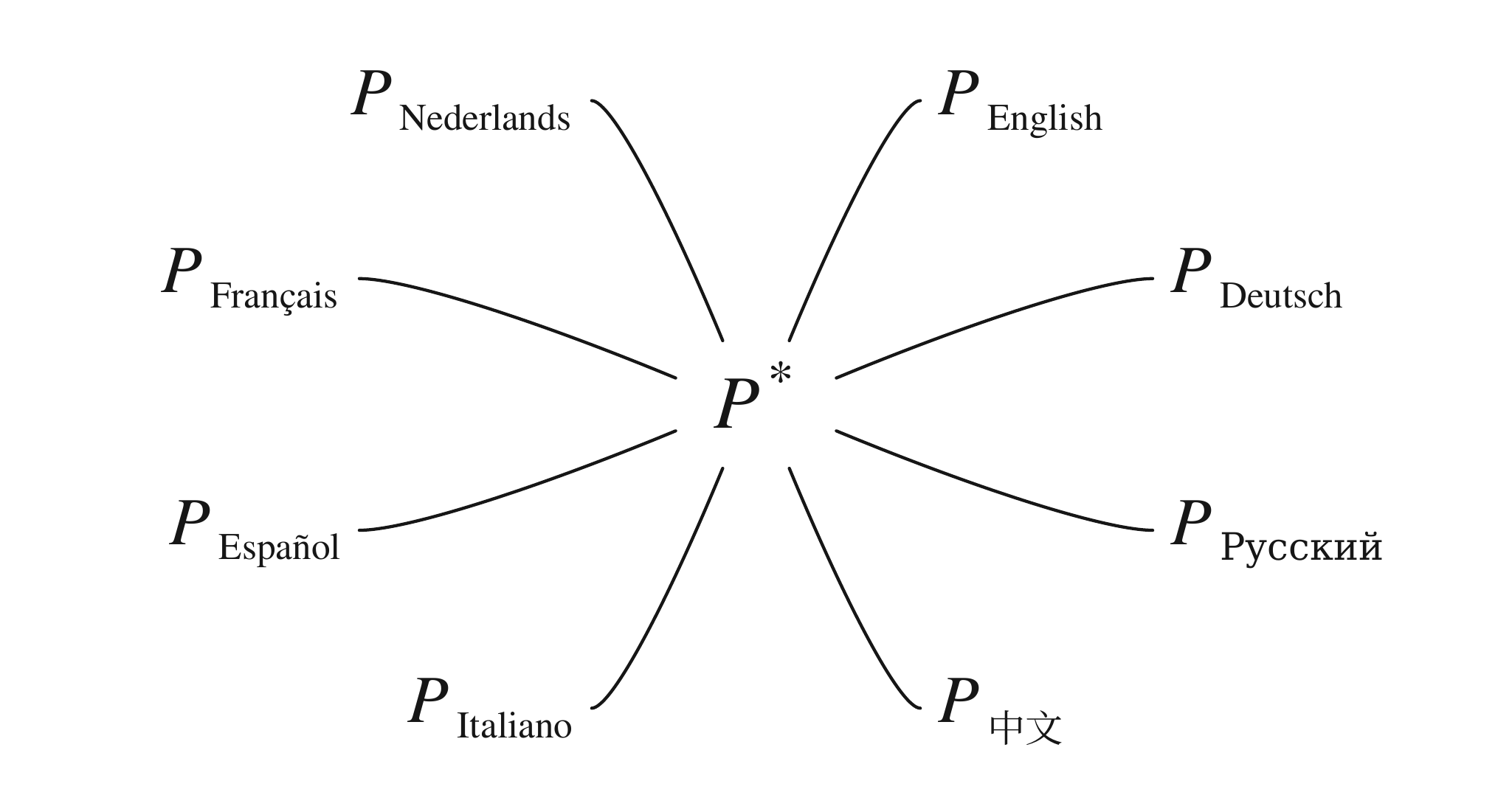}
    \caption{\textbf{The fixed-point distribution.}
Autoregressive LLMs parametrize language-dependent joint probability distributions over token sequences through their final-layer activations. We propose that, in intermediate layers, their hidden representations approach a common fixed-point probability distribution $P^*$, invariant under coarse-graining along the token axis. Through the Renormalization Group framework of statistical physics, this hypothesis predicts that correlations and fluctuations should follow the same scaling laws across languages, despite their different microscopic statistics (see Eqs.~\eqref{eq:universal-C} and \eqref{eq:universal-f} for examples).
}
\label{fig:P-star}
\end{figure}

The most fundamental object in the RG framework is the so-called RG fixed point $P^*$, a probability distribution that remains invariant under coarse-graining and appropriate rescaling of variables. Such distributions describe systems whose statistical properties are unchanged when observed at different resolutions.
The Central Limit Theorem (CLT) provides a simple example of an RG fixed point. If the token representations in Fig.~\ref{fig:schemes}a were independent, the coarse-grained variables $\mathbf{x}^a_t$ would follow a Gaussian probability distribution after appropriate rescaling (\(\mathbf{x}_t^{a}\mapsto \sqrt{a}\,\mathbf{x}_t^{a}\)), independently of the original distributions of the $\boldsymbol{x}_t^{a=1}$. This Gaussian distribution constitutes an RG fixed point, since further averaging and rescaling leave it unchanged. RG theory extends this notion of universality to systems with long-range correlations, where the standard CLT does not apply and coarse graining can instead lead to other (potentially non-Gaussian) fixed-point distributions.

RG fixed points provide a theoretical explanation for universality, as systems with different microscopic properties can converge toward the same fixed point distribution $P^*$ under coarse graining, thereby sharing universal large-scale statistical properties.
As an example from physics, uniaxial ferromagnets near their spontaneous magnetization transition at some critical temperature $T_c$, and fluids near their critical point characterized by a particular combination of high pressure and high temperature, share a common RG fixed point. 
Consequently, the cumulants of their probability distributions, 
which determine many experimentally measurable quantities, follow the same scaling laws near criticality.
For example, the characteristic length of correlations in each of these systems, called \textit{correlation length} $\xi$, diverges at the critical point as $\xi\sim |T-T_c|^{-\nu}$, with \textit{the same} critical exponent $\nu$. 
While the critical temperatures and proportionality constants are system-dependent, the critical exponents such as $\nu$ are a property of the fixed point, and thus universal~\citep{Car96}.
In our present context, we propose that autoregressive LLMs transform the probability distribution of tokens from different languages into a common fixed point probability distribution $P^*$ in their intermediate representations (see Fig.~\ref{fig:P-star}), and provide initial evidence to support this claim.

\section{Related work}

\subsection{Criticality in text and LLMs}
A hallmark of a \textit{critical system} is that the correlations between its constituents decay as power laws of their distance~\citep{Car96}, and indeed, power-law correlations have been observed in natural text~\citep{ebeling1994entropy,lin2017critical,cagnetta2024structure}.
Power laws are intimately related to notions of \textit{scale invariance}, since they do not change in functional form by a rescaling of distances:
if a correlation function $C(r)$ decays with the distance $r>0$ as  $C(r)=Ar^{-\alpha}$, for some constant amplitude $A$, then $C(br)=b^{-\alpha}C(r)$, for any rescaling factor $b>0$.\footnote{Conversely, any nonzero differentiable function satisfying $C(br)=g(b)C(r)$ has this power-law form~\citep{newman2005power}.}
Furthermore, natural text has other power-law dependencies, 
known by names such as Zipf’s law, Heaps’ law, Ebeling’s method, Taylor’s law, and Hilberg’s Hypothesis~\citep{Tak19}. 
In turn, autoregressive transformers display power-law dependencies called neural scaling laws~\citep{Kap20,cagnetta2026deriving,liu2026neural}, where, for example, the loss function decreases as a power law of the size of
the network. 

\subsection{The Renormalization Group in neuroscience}
Brain activity has long been argued to operate close to a critical point, with scale-free dynamics observed across multiple spatial and temporal scales~\citep{LinkenkaerHansen2001,Tagliazucchi2012}. 
At a functional level, the proximity of brain dynamics to criticality has been proposed to benefit neural computation by enhancing susceptibility to weak stimuli and broadening the dynamical range over which inputs can be distinguished~\citep{Kinouchi2006,Shew2009}; and even playing a role in shaping different states of consciousness~\citep{CarhartHarris2014EntropicBrain}.

Remarkably, mouse~\citep{Mes19} and human~\citep{Topal2026Scaling} neural activity has been shown to exhibit approximate scale invariance under coarse graining, using a protocol that averages maximally correlated neurons, given the absence of a well-defined neuron ordering.

Along the temporal axis, and directly parallel to our present work in LLMs, brain activity has been shown to exhibit power-law spectra, $f(k)\sim k^{-\gamma}$, with $f(k)$ quantifying the strength of neural fluctuations at each frequency $k$~\citep{He2014ScaleFree} (See Sec.~\ref{sec:Methods} for the definition of $f(k)$ in LLM activity). 
Interestingly, the exponent $\gamma$ varies across brain regions and changes during task performance, suggesting a functional relevance of such scaling properties~\citep{He2011ScaleFree}. 

\subsection{Central layers}
\label{sec:central-layers}
The intermediate layers of autoregressive LLMs occupy a distinctive position between the input, where representations encode
the identity of individual tokens, and the output, where they are shaped by the objective of predicting the next token.
Far from these two extremes, a growing body of literature has found the most abstract and general representations: intermediate layers exhibit the strongest representational similarity between translations
\citep{wu2025semantic,liu-niehues-2025-middle,Ace26SynSem} and between image--caption pairs \citep{Ace26-a}; last-token representations have the highest intrinsic dimension~\citep{cheng2025emergence}; tokens are maximally linear-predictive of human brain activity during language comprehension
\citep{Cau22Brain,antonello2024evidence,cheng2026abstraction}; and embedding-based semantic downstream tasks have maximal performance, together with best token-axis compression capabilities measured by minimum prompt entropy~\citet{skean2025layer}.
From a more theoretical perspective, recent work shows that the layer profile of representation similarity between translations can be qualitatively reproduced by synthetic grammars, where synthetic translations are modeled as sequences of symbols that share the deep latents of a common generative process but differ in surface-level production rules~\citep{doshi2026theory}.

\subsection{Interpretability and the physics of neural representations}
The massive technological and societal impacts of neural networks and the ever-increasing list of risks associated with their use have motivated the fast development of interpretability methods, to understand how such networks encode information in their representations. A branch of such methods focuses on individual features or specific computational mechanisms \citep{Ber24,Ferrando2024}. A complementary approach, inspired by Statistical Mechanics, seeks to describe the collective organization of neural representations through simple mathematical laws and universal statistical properties \citep{Bah20,Sim26}. Recent studies illustrate the potential of this approach, for example by using linear-response theory to identify functional components of transformers \citep{Bak26} and by relating the geometry of learned representations to statistical symmetries in language \citep{Kar26}.~\citet{Gre26} proposed the Renormalization Group as a principled framework for interpretability, aiming to identify the relevant collective degrees of freedom governing neural network behavior, construct simpler effective descriptions that preserve their macroscopic properties, and ultimately establish quantitative bounds on the influence of neglected microscopic details.
Below, we provide empirical evidence that the statistical organization of LLM representations exhibits signatures compatible with the presence of an RG fixed point, thus supporting these perspectives with concrete evidence.

\section{Methods}
\label{sec:Methods}

\subsection{Notation}
We define $\boldsymbol{x}_t \in \mathbb{R}^E$ as the representation of a token at position $t$ in a given layer $\ell$ of an LLM. 
We omit the layer index to make notation lighter. We use $L$ for the number of layers of an LLM, and thus $\ell/L$ is the relative depth. 

\subsection{Datasets, models and preprocessing}

We use roughly 13,000 sentences from commonly used parallel corpora (Opus Books~\citep{opus_books}, WMT17~\citep{WMT17} and Europarl~\citep{koehn2005europarl}) in eight different languages; English, Italian, German, Spanish, French, Dutch, Russian, and Chinese. We use pretrained base versions of three autoregressive transformer models from different model families:
Apertus-8b~\citep{Apertus2025},
Gemma~3-12b~\citep{GemmaTeam2025}, and
Qwen3-8b~\citep{Yang2025Qwen3}.
For each model, we extract the residual-stream hidden representations at every transformer layer, including the embedding representation.

To mitigate anisotropy confounders in scalar products~\citep{mu2018anisotropy,jorgensen2023anisotropy}, we remove the corpus mean at each token position, obtaining $\mathbb{E}_{\text{data}} \boldsymbol{x}_t = 0$. 
To avoid massive activations~\citep{sun2024massive} and outlier dimensions~\citep{removing-outlier-dims}, we clip activations to their $0.05$ and $0.95$ quantile values per sentence, as done in~\citet{platonic}. 
For further details about datasets and preprocessing, see Appendix~\ref{app:Datasets}.

\subsection{Coarse-grained variables}
Using the coarse-graining protocol sketched in Fig.~\ref{fig:schemes}a, the coarse-grained tokens are defined by averaging neighboring token positions

\begin{equation}
    \boldsymbol{x}_t^{a} =
    \frac{1}{a}\sum_{j=0}^{a-1} \boldsymbol{x}_{at+j}
    \label{eq:coarse-graining}
\end{equation}
Eq.~\ref{eq:coarse-graining} features a small abuse of notation, since the time $t$ on the left hand side is the coarse-grained token position, measured in units of the coarse-grained token distance: a separation $\tau$ between coarse-grained tokens at $a$ resolution corresponds to $a \tau$ tokens at the original resolution ($a=1$), as shown in Fig.~\ref{fig:schemes}a.

\subsection{Two-point Correlation Function}

As a measure of correlations between tokens separated at token-distance $\tau$, we use the scalar product between them, 
\begin{equation}
    G^a(t,\tau) = \mathbb{E}_{\text{data}}\;
    \boldsymbol{x}_t^a \cdot \boldsymbol{x}_{t+\tau}^a,
    \label{eq:two-point-unnormalized}
\end{equation}
with an explicit dependence on the absolute position $t$ of one of the tokens.
We also define 
\begin{equation}
    G^a(\tau) = 
    \mathbb{E}_t \;
    \mathbb{E}_{\text{data}}\;
    \boldsymbol{x}_t^a \cdot \boldsymbol{x}_{t+\tau}^a
    \label{eq:two-point-unnormalized-TI}
\end{equation}
as its average in $t$, such that $\mathbb{E}_t \; G(t,\tau) = G(\tau)$, removing information about absolute position $t$.
Fig.~\ref{fig:translational-invariance} in Appendix~\ref{app:translational-invariance} shows that, away from the beginning of sentences, the correlations become translationally invariant, i.e., for large values of $t$, $G(t,\tau) \approx \mathbb{E}_t\;G(t,\tau)$. 
Because of this asymptotic \textit{symmetry}, in the following we always average out $t$ by taking the expectation across token positions.

Since the neural activity at different levels of coarse graining naturally has different scales, we normalize the correlations by the variance  of the activations.\footnote{Given that the activations are normalized to have 0 mean, the variance of the activations at a given token position $t$ is $Var(\boldsymbol{x}^a_t) = \mathbb{E}_{\text{data}}\; \boldsymbol{x}^a_t \cdot \boldsymbol{x}^{a}_t$.}
\begin{equation}
    C^a(\tau) =  
    \frac{
    \mathbb{E}_{t}\;
    \mathbb{E}_{\text{data}}\; 
    \boldsymbol{x}_{t}^a \cdot \boldsymbol{x}_{t+\tau}^a
    }
    {
    \mathbb{E}_{t}\; 
    \mathbb{E}_{\text{data}}\;
    \boldsymbol{x}_{t}^a
    \cdot \boldsymbol{x}_{t}^a
    } 
    \label{eq:two-point}
\end{equation}

\subsection{Discrete Cosine Transform}
\label{sec:DCT}
We apply an orthonormal type-II Discrete Cosine Transform (DCT-II) independently to each neuron of each layer along the token axis:

\begin{equation}
    \mathbf{y}_k = \sum_{t=0}^{T-1}\mathbf{x}_t \phi_k(t),
    \label{eq:cosine-transform}
\end{equation}
where $\phi_k(t)=c_k \cos{[\frac{\pi}{T}(t+\frac{1}{2})k]}$ is a normalized cosine wave of frequency $k$ along the token axis, with $c_0=T^{-1/2}$ and $c_k=(T/2)^{-1/2}$ for $k>0$. 
This transformation is standard in the context of computer vision and image compression\citep{wallace1991jpeg}. It was used by~\citet{fourier-LLMs}, who found that different linguistic information is encoded at different length scales in LLMs, and by~\citet{he-etal-2023-fourier}, who compressed LLM representations in BART encoders.\footnote{The DCT was chosen over the standard Discrete Fourier transform because the LLM activity is real-valued, so that the generation of complex-valued frequency modes can be avoided, as argued in~\citet{fourier-LLMs}.}

The associated wavelength $\lambda_k$ of each cosine mode is $\lambda_k = \frac{2T}{k}$ tokens for $k>0$, whereas the $k=0$ frequency mode is proportional to the average along the token axis (see Fig.~\ref{fig:schemes}b). 
The DCT is invertible, and the inverse transformation reads 
\begin{equation}
    \mathbf{x}_t = \sum_{k=0}^{T-1}\mathbf{y}_k \phi_k(t).
    \label{eq:inverse-DCT}
\end{equation}
Eq.~\ref{eq:inverse-DCT} is instructive because it shows that the time series defined by each neuron of each token $\mathbf{x}_t$, $t=0,...,T-1$, is expanded in an orthonormal basis of vectors $\phi_k\in \mathbb{R}^T$, for $k=0,...,T-1$, using coefficients $\mathbf{y}_k$.\footnote{The $\phi_k(t)$ vectors form an orthonormal basis in $\mathbb{R}^T$ for both the token position ($t$) and frequency ($k$) axes because both $\sum_{k=0}^{T-1}\phi_k(t) \phi_{k}(t')=\delta_{t,t'}$ and 
$\sum_{t=0}^{T-1}\phi_k(t) \phi_{k'}(t)=\delta_{k,k'}$ hold, respectively.} Thus, each component of each frequency mode $\mathbf{y}_k$ quantifies how much each component of $\mathbf{x}_t$ resembles a cosine wave of frequency $k$.
The frequency $k$ of each mode determines how fast the signal oscillates along the token axis, while each frequency mode represents coherent spatial fluctuations of $\mathbf{x}_t$ of characteristic scale $\lambda$.

\begin{figure}[H]
    \centering
    \includegraphics[width=0.6\linewidth]{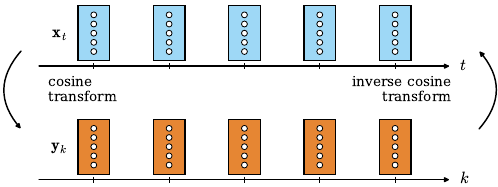}
    \caption{
    \textbf{Cosine transformations.}
    The cosine transformation (Eq.~\ref{eq:cosine-transform}) of the $T$ (blue, above) tokens $\mathbf{x}_t$ in some layer of an LLM generates $T$ (orange, below) frequency-space tokens $\mathbf{y}_k$.
    Reciprocally, the cosine transformation of the $\mathbf{y}_k$ tokens gives back the original tokens.}
    \label{fig:DCT}
\end{figure}

The orthonormality of the $\phi_k(t)$ vectors implies that transformations~\eqref{eq:cosine-transform} and~\eqref{eq:inverse-DCT} preserve the norm of the activations

\begin{equation}
   \sum_t ||\mathbf{x}_t||^2 = \sum_k ||\mathbf{y}_k||^2.
\end{equation}
In the physics literature, the square norm $||\mathbf{y}_k||^2$ is typically called the \textit{power} of each frequency mode $\mathbf{y}_k$.~\footnote{For instance, in the case of light (an electromagnetic wave), the power of each frequency mode of the electric field is proportional to the energy transported by that mode per unit time~\citep{jackson1999classical}. For a nearly monochromatic light, such as a red laser beam, power is concentrated around a single frequency, whereas for other light sources such as sunlight, it is distributed over a broad range of frequencies.}
The fraction of squared norm $f(k)$ of the sequence $\{\mathbf{x}_0$, ..., $\mathbf{x}_{T-1}\}$ contained in each frequency mode $\mathbf{y}_k$ is
\begin{equation}
f(k)
= 
\frac{ \mathbb{E}_{\text{data}}\;\left\|\mathbf{y}_{k}\right\|^2}
{\mathbb{E}_{\text{data}}\;\sum_{q=0}^{T-1}\left\|\mathbf{y}_{q}\right\|^2}
.
\label{eq:power-spectra}
\end{equation}

\subsection{Neighborhood similarity}

Given two representations of a dataset, different measures can be used to quantify how similar they are~\citep{review-rep-sim,sucholutsky2025alignment}. 
We chose neighborhood comparisons because they have shown robust behavior in high-dimensional representation spaces, while linear metrics such as CKA can yield weaker similarity signals~\citep{Bansal2021, Ace26-a, cheng2025emergence, platonic}.

We measure the similarity between two representations A and B, corresponding to neural activity in an LLM processing sentences in two languages, by computing the average rank in a representation of the nearest neighbor of the other representation:
\begin{equation}
    \text{Similarity}
    = 1 - \frac{1}{N_s^2}
    \bigg (
    \sum_{i,j:r^A_{ij}=1}r^B_{ij} +
    \sum_{i,j:r^B_{ij}=1}r^A_{ij}
    \bigg ),
\label{eq:Similarity}    
\end{equation}
where $r_{ij}^A=1$ means that sample $j$ is the first neighbor of sample $i$, and $N_s$ is the number of samples. 
In words, Eq.~\ref{eq:Similarity} is interpreted as follows: Given the neural activity in language A (say, English), a given sentence indexed by $i$ has a particular first neighbor, $j$, as measured by the Euclidean $L_2$ distance, computed normalizing each vector to unit length. 
Then, one can ask if the neural activity in language B (say, Chinese) associated with the translations of data points $i$ and $j$ is also close. That is quantified by the sum of $\sum_{ij:r_{ij}^A=1}r^B_{ij}$ of Eq.~\ref{eq:Similarity}. 
Analogously, the second sum in Eq.~\ref{eq:Similarity} measures if first neighbors in representation B are close neighbors or not in space A. 
Finally, the Similarity in  Eq.~\ref{eq:Similarity} is normalized to have expectation 0 if the two
representations are independent, and approaches 1 if the first neighbors in both spaces coincide.
This metric is a symmetrized version of the Information Imbalance (II) introduced in~\citet{inf-imb}, used to measure relative information content between representations in~\citet{cheng2025emergence},~\citet{Ali-noise} and~\cite{Ace26-a}, and was also used to measure semantic and syntactic similarities in~\citet{Ace26SynSem}. 

\section{Results}
\label{sec:results}
As argued in the introduction, an RG fixed point is the most fundamental mathematical object behind large-scale universality in physics, and would correspond here to a joint probability distribution $P^*$ of deep representations that is invariant under coarse graining.
The presence of such a scale-invariant distribution has several consequences on the structure of correlations between tokens, and below we provide initial evidence for a subset of them.

\subsection{Universality in position space}
\label{sec:results-two-point}

\begin{figure}[t!]
    \centering
    \includegraphics[width=\linewidth]{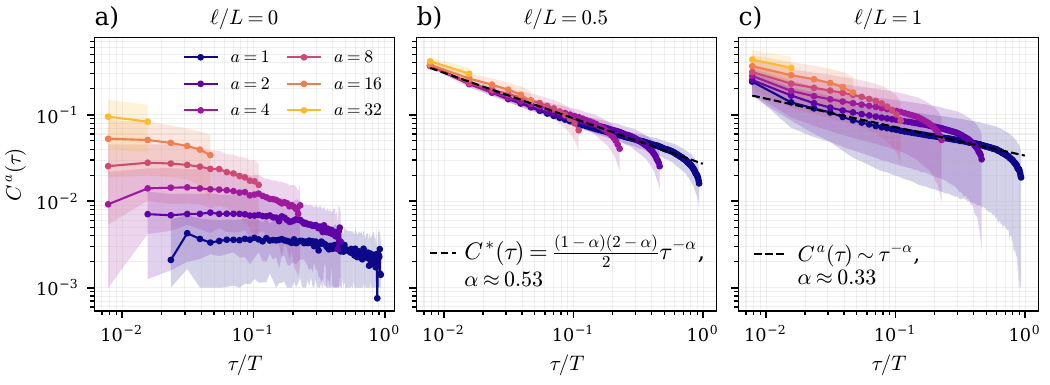}
    \caption{\textbf{Effect of coarse graining on correlations.}
    Two-point correlation function $C^{a}(\tau)$ (Eq.~\ref{eq:two-point}) as a function of token distance $\tau$ for several values of the coarse-graining parameter $a$. Panels a, b, and c show the embedding ($\ell=0$), central ($\ell = L/2$) and last ($\ell = L$) layers of Qwen3-8b, respectively. Similar results for Apertus-8b and Gemma3-12b are shown in Appendix~\ref{app:collapse-gemma-apertus}. 
    Shaded areas correspond to one standard deviation across languages. 
    At the central layer, the linear fit in log-log scale is obtained using only one parameter, fitting the universal correlations from Eq.~\ref{eq:universal-C}, while at the last layer the linear fit is obtained with two parameters, offset and slope.
    }
    \label{fig:collapse}
\end{figure}

Fig.~\ref{fig:collapse} shows the two-point correlation function $C^a(\tau)$ (see Eq.~\ref{eq:two-point}) as a function of the distance $\tau$ between tokens, for several values of the coarse-graining scale $a$.
Fig.~\ref{fig:collapse}a shows the embedding layer, before any computation is performed by the transformer. Note that, at each coarse-graining step, the number of variables is reduced by half by construction, and thus increasing the $a$ values results in shorter curves in the plot. Successive coarse-graining steps increase the alignment between tokens, but the overall shape of each curve is roughly stable, that is, the curves show a weak decay with $\tau$.

At the central layers (Fig.~\ref{fig:collapse}b), we observe an approximate power-law decay of the correlations between the original tokens $\boldsymbol{x}_t^{a=1}$.
The sudden drop at the end of the curve is simply related to $\tau$ being large enough to include the first tokens of each sentence. Due to the causal attention masking, they are only weakly correlated to later tokens, and break translational invariance (see Appendix~\ref{app:translational-invariance}).
Remarkably, after coarse graining, the curves computed at different $a$ values \textit{collapse} on top of each other. In other words, the two-point correlations are independent of the resolution $a$ of the representation.

At the last layer (Fig.~\ref{fig:collapse}c), the correlations are still decaying as a power law with $\tau$, but the collapse with respect to $a$ is no longer present, so the representation is no longer scale-invariant along the token axis.  
This shows that a power-law decay of correlations, as previously reported for the statistics of natural text~\citep{Tak19,cagnetta2024structure}, does not necessarily imply invariance under coarse-graining at the accessible resolution. 

Furthermore, we highlight that the dispersion across languages is significantly larger in the embedding and last layers with respect to the central layer, as shown by considerably wider standard deviation areas. From an RG perspective, since language-dependent information such as syntax is expected to be encoded locally~\citep{fourier-LLMs}, and thus progressively removed by coarse graining, if the representations of different languages approach the same fixed point distribution $P^*$ at central layers, their normalized correlation functions $C^a(\tau)$ are expected to converge across languages in the limit of large $a$ and large $\tau$. 

In Sec.~\ref{sec:universal-C} we provide the expression of the universal correlation function $C^*$ fitted in Fig.~\ref{fig:collapse}b, dependent exclusively on the universal exponent $\alpha$. 
To derive $C^*$, we introduce first, in Sec.~\ref{sec:a-star}, the crossover scale $a^*$ above which long-range correlations dominate the variance of coarse-grained activations. We show that $a^*$ vanishes in central layers, and how this implies that the normalized correlations $C^a(\tau)$ become invariant under coarse-graining, as well as language independent, working in the approximation of large $a$.
Such a crossover scale is at the core of the RG framework, but its presentation is unavoidably technical. Readers interested uniquely in empirical results may proceed directly to Sec.~\ref{sec:results-frequency}.

\subsubsection{The crossover scale $a^*$}
\label{sec:a-star}

\begin{figure}[t]
    \centering
    \includegraphics[width=\linewidth]{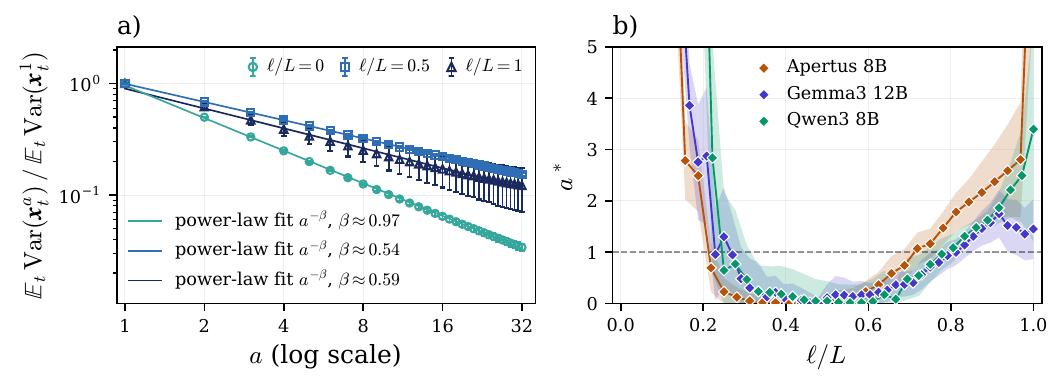}
    \caption{\textbf{Scaling of the variance under coarse graining.} Panel a): Variance of the coarse-grained activations, $\mathbb{E}_t Var(x_t^a)$, normalized by the same variance at $a=1$, as a function of the coarse-graining parameter $a$, for the embedding ($\ell/L=0$), central ($\ell/L=0.5$), and last ($\ell/L=1$) layers of Qwen3-8B. Solid lines correspond to power-law fits $\sim a^{-\beta}$, with $\beta\approx 0.97$, $0.54$, and $0.59$, respectively. 
    Panel b):  Crossover scale $a^*$ (Eq.~\ref{eq:a-star}) as a function of relative layer depth for three different LLMs. 
    Error bars and shaded areas represent one standard deviation across languages.}
    \label{fig:scaling-arguments-main}
\end{figure}

We start by describing the scaling of the variance of coarse-grained tokens, $Var(\mathbf{x}_t^a)$, appearing in the denominator of the correlation function from Eq.~\ref{eq:two-point}.
In the coarse-graining procedure described in Fig.~\ref{fig:schemes}a, we average $a$ contiguous tokens of each layer. 
By the Central Limit Theorem (CLT), averaging approximately independent random variables produces a Gaussian distributed coarse-grained variable whose variance decays approximately as $1/a$. At the initial layer, Fig.~\ref{fig:scaling-arguments-main}a shows that $Var(\mathbf{x}_t^a)$ scales with an exponent close to 1, indicating that the correlations between tokens are weak. 
If instead correlations are stronger, as in Fig.~\ref{fig:collapse}b and c, the CLT does not apply, and the variance scales instead as $a^{-\beta}$, with an exponent $\beta$ far from 1, as shown in Fig.~\ref{fig:scaling-arguments-main}a. 

At central layers, the exponent $\beta \approx 0.54$ governing the variance scaling is close to the exponent $\alpha \approx 0.53$ governing the decay of correlations (see Fig.~\ref{fig:collapse}b).\footnote{We do not expect exact agreement over the limited range of coarse-graining scales accessible numerically, due to finite size effects, such as finite $T$ and finite $a$.} As we show next, the approximate agreement between these exponents is precisely what allows the normalized correlations to become nearly invariant under coarse-graining.

\paragraph{Scaling arguments.}
To understand the collapse of Fig.~\ref{fig:collapse}b, we decompose the behavior of Eq.~\ref{eq:two-point} into the $a$-scaling of the numerator, $G^a(\tau)$, and that of the denominator, $Var(\mathbf{x}_t^a)$.
For the numerator, a power-law decay of the original tokens at resolution $a=1$, $G(\tau)= g \tau^{-\alpha}$,
allows to compute the scaling of the unnormalized correlations $G^a(\tau)$ between coarse grained tokens $\boldsymbol{x}_t^a$ at larger values of $a$, 
\begin{equation}
G^a(\tau) =
\mathbb{E}_{\text{data}} \; 
\mathbb{E}_t \;
\boldsymbol{x}^a_t \cdot \boldsymbol{x}^{a}_{t+\tau} 
= g \; (a \tau)^{-\alpha}
,    
\label{eq:G-asyptotic-a-scaling}
\end{equation}
as we show in Appendix~\ref{app:G-scaling}, working on the large $\tau$ approximation.
Then, the $a$ scaling of the denominator of $C^a(\tau)$, corresponding to the variance of the coarse-grained activations, is calculated in Appendices~\ref{app:var-scaling} and~\ref{app:two-point-variance-power-law} in the limit of large $a$, and gives
\begin{equation}
    \mathbb{E}_t \; 
    Var(\boldsymbol{x}^a_t) = 
    \mathbb{E}_t \; 
    \mathbb{E}_\text{data}\;
    \boldsymbol{x}^a_t \cdot \boldsymbol{x}^{a}_t 
    =\underbrace{A a^{-\alpha}}_{\text{leading}} + \underbrace{B a^{-1}}_{\text{subleading}} + \mathcal{O}(a^{-2}).
    \label{eq:var-AB}
\end{equation}
Eq.~\ref{eq:var-AB} shows that the variance scaling with $a$ has a \textit{leading} term $A a^{-\alpha}$ matching the exponent of Eq.~\ref{eq:G-asyptotic-a-scaling}, and a \textit{subleading} term $B a^{-1}$, with the CLT exponent.
For \textit{finite} values of $a$, both the leading and subleading terms can coexist. We define the \textit{crossover scale}

\begin{equation}
    a^*=(|B|/A)^{1/(1-\alpha)}
    \label{eq:a-star}
\end{equation}
as the value of $a$ at which both terms coincide. This depends on the ratio $B/A$ of the coefficients, which determines how much the subleading term weights with respect to the leading term.
Appendix~\ref{app:two-point-variance-power-law} shows that such ratio is non-universal, since

\begin{equation}
    A = \frac{2g}{(1-\alpha)(2-\alpha)},
    \qquad
    B = G(0) + 2g\zeta(\alpha),
    \label{eq:AB}
\end{equation}

both depending on parameters computed at the original resolution $a=1$: $g$ is fitted from the power law decay of the correlations, $G^{a=1}(\tau)=g \tau^{-\alpha}$, $G(0)=\mathbb{E}_t Var(\boldsymbol{x}^{a=1}_t)$. $\zeta(\alpha)$ is the Riemann zeta function evaluated at the fitted exponent $\alpha$. 

If the neural activity has an RG fixed-point probability distribution $P^*$ in central layers, $a^*$ is expected to vanish there, since otherwise $a^*$ would be reduced by a factor of $2$ by coarse graining,\footnote{All length scales shrink after coarse graining. For example, the total number of tokens, $T$, also shrinks by a factor $2$, as shown in Fig.~\ref{fig:collapse}.} and the probability distribution that generated such $a^*$ would not be invariant under coarse graining.
Fig.~\ref{fig:scaling-arguments-main}b shows that $a^*$ is large at initial layers, roughly vanishes in central layers, and is of order 1 in the last layers. Next, we show how this result implies the existence of an universal correlation function. 

\subsubsection{The universal correlation function $C^*(\tau)$}
\label{sec:universal-C}
For $\tau,a\gg 1$, dividing Eq.~\ref{eq:G-asyptotic-a-scaling} by Eq.~\ref{eq:var-AB} gives the normalized correlations $C^a(\tau)$ of Eq.~\ref{eq:two-point} that, in terms of the crossover scale $a^*$, gives

\begin{equation}
    C^a(\tau) = \frac{(1-\alpha)(2-\alpha)}{2}\,
    \frac{\tau^{-\alpha}}{1 + \left(a^*/a\right)^{1-\alpha}}.
    \label{eq:C-a-star}
\end{equation}
If the probability distribution of the neural activity is at a fixed point, the crossover scale $a^*$ must vanish, giving
\begin{equation}
    C^*(\tau) = \frac{(1-\alpha) (2-\alpha)}{2} \tau^{-\alpha}.
    \label{eq:universal-C}
\end{equation}
Thus, in this limit, $C^*(\tau)$ is expected to be universal across languages and resolutions, depending only on the universal exponent $\alpha$, which is a property of the fixed-point probability distribution $P^*$.
Fig.~\ref{fig:collapse}b shows a very good agreement between $C^*(\tau)$ and the empirical correlations measured across our pool of languages and our numerically accessible resolutions. 

\subsection{Universality in frequency space}
\label{sec:results-frequency}

\begin{figure}[t]
    \centering
    \includegraphics[width=\linewidth]{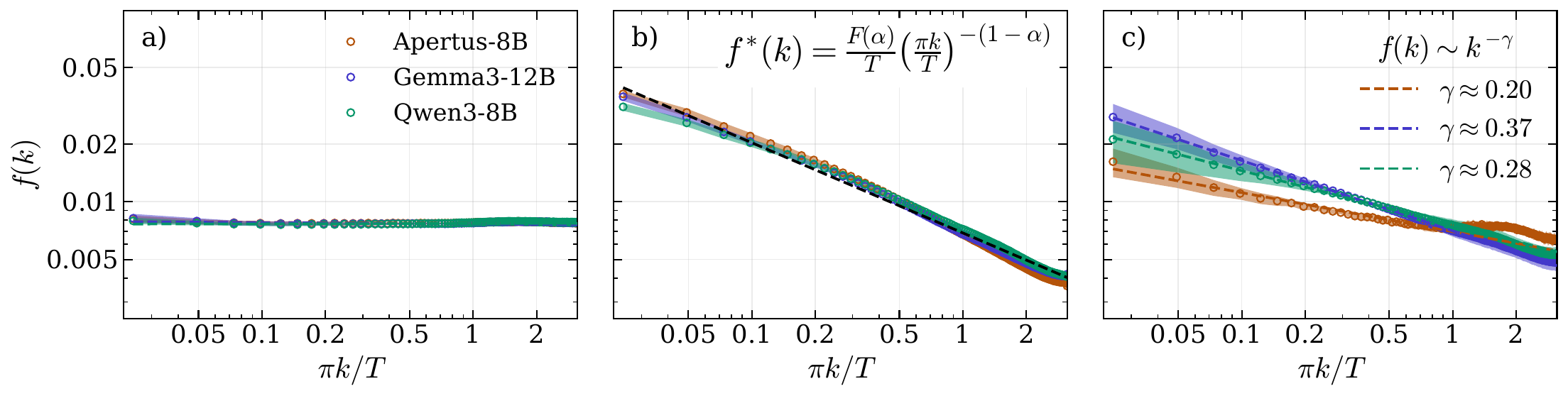}
\caption{
\textbf{LLM power spectra.}
Fraction $f(k)$ of square norm of neural activity along different frequency modes $\mathbf{y}_k$ (Eq.~\ref{eq:power-spectra}), computed at the embedding, central, and last layers of three different models, averaged across languages (See Appendix~\ref{app:Datasets} for information about corpora and preprocessing).
In the central panel, the black dashed line is the parameter-free prediction from Eq.~\ref{eq:universal-f}, with $\alpha\approx 0.53$. This value is taken from the universal correlation function~\eqref{eq:universal-C} fitted to Qwen3-8b in Fig.~\ref{fig:collapse}b. $T=128$ is the number of tokens per sentence. 
}
\label{fig:power-spectra-by-depth}
\end{figure}

In this section, we decompose the neural activity into frequency modes along the token axis, as sketched in Fig.~\ref{fig:schemes}b, and detailed in Sec.~\ref{sec:Methods}. We work at the original resolution $a=1$, i.e., without coarse graining, and thus we drop the $a$ index.
Such frequency decomposition allows us to separate correlations across scales $\lambda_k=2 T / k$ along the token axis, and provides additional evidence consistent with the presence of a common RG fixed-point distribution $P^*$ in central layers.

Fig.~\ref{fig:power-spectra-by-depth} displays the fraction of square norm $f(k)$ of the activations along each frequency mode $\mathbf{y}_k$ in the embedding, central and last layers (see Eq.~\ref{eq:inverse-DCT} and Eq.~\ref{eq:power-spectra}). 

At the embedding layer, $f(k)$ is close to being flat, in compliance with approximate CLT scaling of the variance of coarse-graining activations in Fig.~\ref{fig:scaling-arguments-main}, since independent tokens would have a constant $f(k)$.
At the other extreme of the network, the last layer shows features which are clearly non-universal: The curves do not collapse across models, their exponents present large discrepancies, and, for Apertus, $f(k)$ presents a step-like behavior at high frequencies, thus breaking the approximate power-law decay present at smaller frequencies. This is again consistent with the results of the previous section, where $C^a(\tau)$ is not invariant to coarse graining (See Fig.~\ref{fig:collapse}c).\footnote{We checked that shuffling the tokens in each sentence destroys the power-law decay of $f(k)$, giving  flat power spectra (i.e., $\gamma_{control}=0$, not shown here). Appendix~\ref{app:training-dynamics-control} shows, using Pythia training checkpoints, that the power-law decay of $f(k)$ is absent at initialization, and develops through training.}

Central-depth layers show an approximate power law decay $f(k) \sim k^{-\gamma}$, roughly shared across models and languages. 
The value of $\gamma$ is maximum at central layers, corresponding to representations where the norm is concentrated on the low-frequency modes, i.e., large-scale patterns of neural activity along the token axis. 
From an RG perspective, the scale-free $f(k)$ in central layers is expected to be universal across models and languages if the representations of different models approach the same fixed-point distribution $P^*$, since their large-scale statistical properties should become independent of microscopic details, such as differences in tokenization, activation functions, training protocol, etc. 
Fig.~\ref{fig:power-spectra-by-depth}b also shows the universal squared norm decomposition $f^*(k)$ derived below, in Sec.~\ref{sec:universal-f}, using scaling arguments from Sec.~\ref{sec:omega-star}. 
Notably, $f^*(k)$ can be written in terms of the universal exponent $\alpha$ governing the decay of the universal correlations $C^*(\tau)$ from Sec.~\ref{sec:universal-C}, which is a property of the fixed-point probability distribution $P^*$. Thus, in Fig.~\ref{fig:power-spectra-by-depth}b we do not fit any parameter, and show that the exponent $\alpha$ fitted in Fig.~\ref{fig:collapse}b gives a prediction $f^*(k)$ compatible with the empirical norm decompositions across languages and models.\footnote{As shown in Sec.~\ref{sec:omega-star} and Sec.~\ref{sec:universal-f}, our prediction $f^*(k)$ is expected to hold in the limit $1\ll k \ll T / \pi$. Finite-window corrections affect the first few modes, while modes with frequencies such that $\omega_k \gtrsim 1$ are not expected to be universal.}

To emphasize the scale-free property of central layers, Fig.~\ref{fig:k-k-sim}a shows the layer dependence of the sum of the fitted exponent $\alpha$ from the time decay of the two-point correlations ($C(\tau) \sim \tau^{-\alpha}$, Fig.~\ref{fig:collapse}) and the fitted exponent $\gamma$ from the low-frequency decay of the power spectrum ($f(k) \sim k^{-\gamma}$, Fig.~\ref{fig:power-spectra-by-depth}). At central layers, we observe the exponents approximately fulfilling the \textit{asymptotic scaling relation}

\begin{equation}
    \alpha + \gamma = 1,
    \label{eq:asymp-scaling-relation}
\end{equation}
which is expected for power-law decaying two-point correlations with exponent $0<\alpha<1$, provided that the frequencies $\omega_k = \pi k / T$ considered are \textit{sufficiently small}. 
Here, sufficiently small corresponds to frequencies significantly smaller than a crossover frequency $\omega^*$ that we define in Sec.~\ref{sec:omega-star}, below which long-range correlations dominate $f(k)$.

Next, in Sec.~\ref{sec:omega-star}, we outline the main scaling arguments to derive Eq.~\ref{eq:asymp-scaling-relation}, and why it holds approximately only in central layers. Furthermore, we show that the scale $\omega^*$ is connected with the scale $a^*$ defined in Eq.~\ref{eq:a-star} by $\omega^* \sim 1/a^*$. Sec.~\ref{sec:universal-f} utilizes these results to define the universal $f^*(k)$ in Eq.~\ref{eq:universal-f}.
Readers interested uniquely in empirical results may proceed directly to Sec.~\ref{sec:k-k-II}.

\subsubsection{The crossover frequency $\omega^*$}
\label{sec:omega-star}

In translationally invariant and infinitely long one-dimensional systems, the two-point correlation function and the square norm along frequency modes are known to be related by the Wiener-Khinchin relation 
\begin{equation}
S(\omega_k) = \sum_{\tau=-\infty}^\infty G(\tau) e^{-i\omega_k \tau},
\label{eq:Wiener-Khinchin}
\end{equation}
where $\omega_k = \pi k / T$. $S(\omega_k)$ approximates $\mathbb{E}_{\text{data}} ||\mathbf{y}_k||^2$ in the limit of long sequences ($T\gg 1$) and small values of $\lambda_k / T$ ($k\gg 1$). 
Appendix~\ref{app:asymptotic-scaling-relation-k} shows that, if $G(\tau)=g \tau^{-\alpha}$, then, for small angular frequencies $\omega_k \ll 1$,  $S(\omega_k)$  can be expanded as

\begin{equation}
    S(\omega_k) = B + Q \omega_k^{-(1-\alpha)} + \mathcal{O}(\omega_k^2),
    \label{eq:power-asymptotic}
\end{equation}
where, notably, the coefficient $B$ is the same as in Eq.~\ref{eq:var-AB}, and 
\begin{equation}
        Q = 2g\Gamma(1-\alpha)\sin\left(\frac{\pi\alpha}{2}\right),
\end{equation}
with $\Gamma$ being the gamma function. 
Eq.~\ref{eq:power-asymptotic} shows that, for small $\omega_k$, there are two very different terms dominating the norm decomposition of the activations across frequencies: $B$, which is frequency-independent, and $Q (\omega_k)^{-(1-\alpha)}$, which is a power law with exponent $(1-\alpha)>0$. 
Analogously to Sec.~\ref{sec:a-star}, we define the crossover scale $\omega_k^*$, as the value of $\omega_k$ such that $|B| = Q \omega_k^{-(1-\alpha)}$, which gives

\begin{equation}
    \omega_k^* = \left(\frac{Q}{|B|}\right)^{\frac{1}{1-\alpha}}.
\end{equation}
The crossover frequency $\omega_k^*$ is non-universal, since it depends on the parameter $g$ obtained by the fit of the power law decay $G(\tau) = g \tau^{-\alpha}$, and on $G(0)$ through Eq.~\eqref{eq:AB}. $\omega_k^*$ is defined such that for all $\omega_k \ll \omega_k^*$, the $B$ term in Eq.~\ref{eq:power-asymptotic} can be discarded. In such scenario, the norm decomposition $S(\omega_k)$ follows a power law with exponent $1-\alpha$, giving the scaling relation $\alpha + \gamma = 1$. 
$\omega_k^*$ is directly related to $a^*$ by the relation

\begin{equation}
    a^*\omega^* =
    \left[
        \Gamma(3-\alpha)
        \sin\left(\frac{\pi\alpha}{2}\right)
    \right]^{\frac{1}{1-\alpha}}.
\end{equation}
Since in central layers $a^*$ vanishes (see Fig.~\ref{fig:scaling-arguments-main}b), consequently $\omega_k^* \sim 1/a^*$ diverges, and our calculations predict the scaling relation $\alpha + \gamma = 1$ to hold in the central layers.

\subsubsection{Universal squared-norm decomposition $f^*(k)$}
\label{sec:universal-f}

With the computations from Sec.~\ref{sec:a-star} and Sec.~\ref{sec:omega-star}, the fraction of squared norm $f(k)$ (Eq.~\ref{eq:power-spectra}) at modes \(1\ll k\ll T/\pi\) of a sequence of length \(T\) is approximated by the infinite-system spectrum evaluated at \(\omega_k=\pi k/T\),

\begin{equation}
f(k)\approx \frac{S(\omega_k)}{T G(0)}
\approx
\frac{F(\alpha)}{T}
\frac{1+\left(\omega_k/\omega^*\right)^{1-\alpha}}
     {1+F(\alpha)/(\omega^*)^{1-\alpha}}
\,\omega_k^{-(1-\alpha)},
\end{equation}
with $F(\alpha) = -\Gamma(1-\alpha)\sin \left(\frac{\pi\alpha}{2}\right) / \zeta(\alpha) $.
In the limit of $\omega_k^* \rightarrow \infty$, the last equation becomes 
\begin{equation}
    f^*(k) = \frac{F(\alpha)}{T}\left(\frac{\pi k}{T}\right)^{-(1-\alpha)},
    \label{eq:universal-f}
\end{equation}
depending solely on the universal exponent $\alpha$, and the number of tokens $T$. 
The black dashed line in Fig.~\ref{fig:power-spectra-by-depth}b shows then a parameter-free prediction, since we fitted $\alpha$ in Fig.~\ref{fig:collapse}b with the universal correlation function~\eqref{eq:universal-C}.
The approximate agreement with the spectra of three different LLMs, each one averaged across languages, both in \textit{exponent} and \textit{amplitude}, provides further quantitative evidence that their intermediate representations share a universal scale-free correlation structure, consistent with the presence of a common RG fixed point $P^*$.

\subsection{Encoding of meaning in LLMs}
\label{sec:k-k-II}

\begin{figure}[t]
    \centering
    \includegraphics[width=\linewidth]{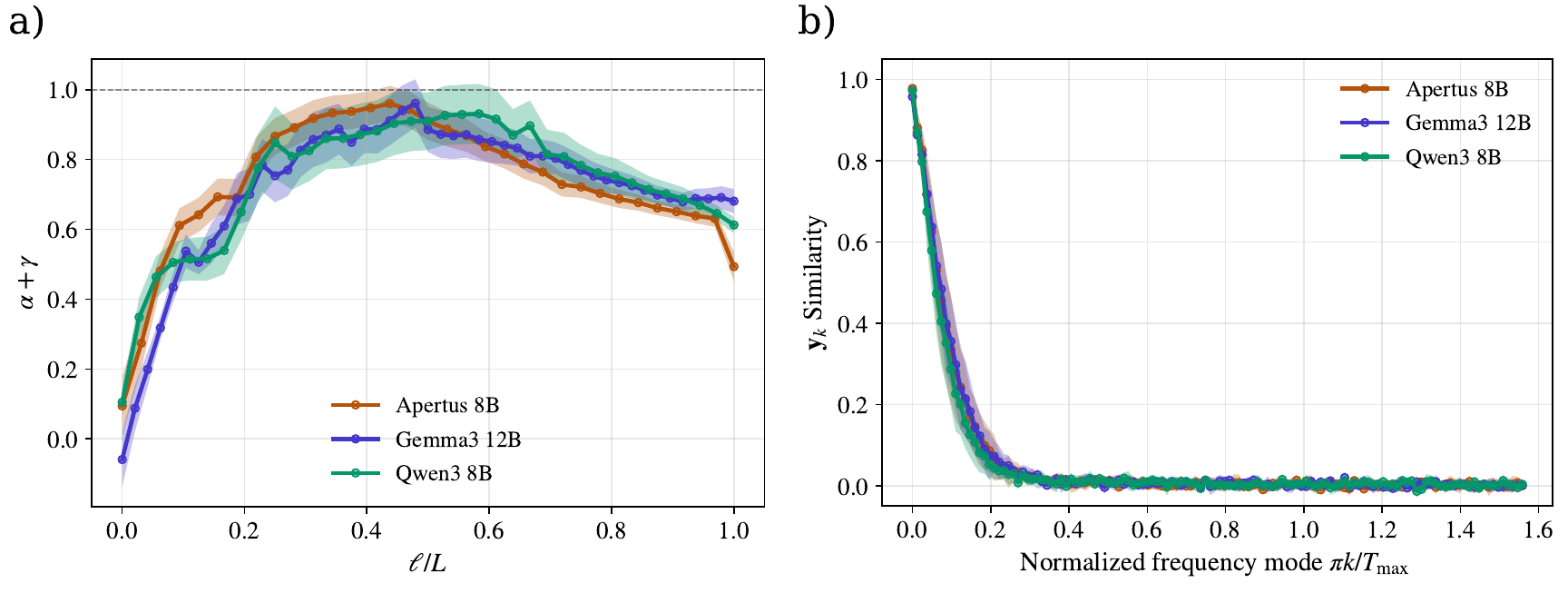}
    \caption{
    \textbf{Spectral signatures of large-scale universality.}
    Panel a: Sum of long-distance two-point correlation exponent $\alpha$ and low-frequency power spectrum exponent $\gamma$, as a function of the relative depth of three different LLMs. 
    Panel b: Similarity between equal-$k$ modes using the central layer of 3 different LLMs, processing translations from different language pairs.
    Error bars correspond to one standard deviation across languages. 
    $T_\text{max}=256$ and $T_\text{min}=128$ are the maximum and minimum token length of the sentences considered, while the horizontal axis reaches $\pi/2$, corresponding to the frequency mode $k = T_{\text{min}}-1$. 
    For details about the datasets and preprocessing pipelines, see Appendices~\ref{app:Datasets} and~\ref{app:pipelines-frequency-similarity}.
    }
    \label{fig:k-k-sim}
\end{figure}

In this section, we focus on the representational similarity between translations, addressed from the perspective of large-scale universality in physics. Applying the DCT along the token axis, we decompose as before the neural activity into frequency modes $\mathbf{y}_k$, each one encoding regular patterns of neural activity of length $\lambda_k = 2 T/k$, as sketched in Fig.~\ref{fig:schemes} and Fig.~\ref{fig:DCT}. 
We expect language-specific information, such as syntax and morphology, to be preferentially encoded at higher frequencies, since it corresponds to short-scale (local) information, in line with the previous classification of linguistic representations in frequency-space from~\citet{fourier-LLMs}, and with the differential encoding of syntactic and semantic information studied in~\citet{Ace26SynSem}.
If the neural activity in the central layers of the network is governed by a fixed-point probability distribution $P^*$, as suggested by our experiments in the two preceding sections, then, the phenomenology of large-scale universality in critical systems suggests that the low frequencies (long wavelengths) along the token axis should contain information shared across different translations.

Fig.~\ref{fig:k-k-sim}b shows the neighborhood similarity (Eq.~\ref{eq:Similarity}) between the frequency mode $\mathbf{y}_k$ of a language and the same frequency mode $\mathbf{y}_k$ of another language, across 7 language pairs and three different LLMs, using their central-layer representation. 
The results are uniform across language pairs and model families, showing that representational convergence is strongly concentrated on low-frequency modes.\footnote{The zero-frequency mode ($k=0$) is proportional to the mean-token representation, which is known to have the strongest neighborhood similarity in position space~\citep{Ace26-a,wang2026mean}. However, Fig.~\ref{fig:k-k-sim}b shows that similarity extends to non-constant, long-wavelength fluctuations. 
}
Embedding and last layers behave similarly, but present smaller similarity values. 
Appendix~\ref{app:k-k-similarities} shows a no-signal control, breaking the correspondence between translated pairs, and reproduces the result using the Neighborhood Overlap metric from~\citet{platonic}, CKA~\citep{CKA}, cosine similarities and symmetrized Ridge regression.

This result presents a novel viewpoint on the encoding of meaning in LLMs, operationalized as shared information between translations, by associating it with large-scale patterns of neural activity along the token axis. Notably, such viewpoint can be framed in terms of the presence of an RG fixed-point probability distribution across tokens, following the phenomenology known from critical systems in a shared universality class. 

\section{Discussion and perspectives}

\subsection{The RG view on representation similarity}

Our results reveal a rich picture of representational convergence in LLMs, which goes significantly beyond empirical observations of shared information. We propose that, in intermediate LLM layers, the joint probability distribution of token representations is close to a common RG fixed-point distribution, \(P^*\), and provide initial empirical evidence supporting this hypothesis.
In particular, we showed that activations are strongly dominated by long-range correlations between tokens in the central layers, displaying universal power laws in position and frequency space, which are independent of language and model family, and are nearly invariant under coarse graining. 

Notably, the RG framework allowed us to show that representational convergence between translations is concentrated on large-scale patterns of neural activity encoded in low-frequency modes along the token axis, providing a novel viewpoint on the encoding of meaning in LLMs. But even more generally, it allows us to distinguish which properties of LLM neural representations are expected to be universal, such as critical exponents (e.g., $\alpha$ and $\gamma$) and the asymptotic form of correlation functions (Eq.~\ref{eq:universal-C}, Eq.~\ref{eq:universal-f}), and which can depend on language- or model-specific details, such as the crossover scales $a^*$, as well as measurements performed at resolution values comparable to this scale, such as those made in the last layers of LLMs (see Fig~\ref{fig:scaling-arguments-main}b).

Our findings open a novel perspective on the statistical-mechanical description of semantic information encoded in the intermediate layers of LLMs.
From an RG viewpoint, abstractions could be described as large-scale collective patterns of neural activity, whose statistical organization is governed by the fixed-point distribution $P^*$.\footnote{
An analogous abstraction arises in statistical physics, where a common statistical field theory captures the universal critical behavior of systems in the same universality class. Following the example given in the introduction, a scalar field $\phi$ can describe the local magnetization of a uniaxial ferromagnet or the local density fluctuations of a fluid.
Consequently, the common fixed-point distribution $P^*[\phi]$ determines the universal scaling laws of the field's cumulants, which govern thermodynamic observables. For example, the magnetic susceptibility $\chi$ and the isothermal compressibility $\kappa_T$ are related to the second cumulants of their respective fields and diverge near their critical points as $\chi,\kappa_T\sim |T-T_c|^{-\gamma_{\mathrm{Ising}}}$, with each system having its own $T_c$, but a shared exponent~\citep{Gol92}.
}
Since an RG fixed point is shared by different systems belonging to the same universality class, $P^*$ provides a natural candidate for a universal probability distribution of abstract representations, independent of the language in which they can be expressed.

\subsection{Universality of semantics} 
A physical framework aiming to describe meaning must necessarily be generic, in order to be applicable to different data modalities, such as vision and audio, which can (at least partially) convey the same information as language, and different processing systems, such as brains and machines with different architectures. Remarkably, RG, the activation frequency decomposition, and the geometrical tools to measure representation similarity are agnostic with respect to the data and architecture details, and can be directly measured in different domains. 
The representational convergence observed between different modalities could potentially be understood in RG terms as the emergence of common large-scale degrees of freedom. Whether these common degrees of freedom exist, and are governed by similar or connected RG fixed points despite the different geometrical and statistical properties of each modality is an exciting open question motivated by our work.

\begin{ack}
The authors thank Francesco Cagnetta, Sebastian Goldt, Gemma Boleda, Valentino Maiorca, Emily Cheng, Matthieu Wyart, Tomás Grigera, Valentín Benedetti, Ignacio Salazar Landea,  Jean-Rémi King and David Melcher for useful feedback and stimulating discussions. Marco Baroni was funded by the European Research Council (ERC) under the European Union’s Horizon 2020 research and innovation program (grant agreement No. 101019291). This paper reflects the authors’ view only, and the ERC is not responsible for any use that may be made of the information it contains. AL and SA acknowledge financial support by the region Friuli Venezia Giulia (project F53C22001770002)
\end{ack}

\bibliographystyle{plainnat}
\bibliography{references}

\newpage
\appendix

\section{Datasets and preprocessing}
\label{app:Datasets}

\paragraph{Datasets.}

\begin{figure}[t]
    \centering
    \includegraphics[width=0.6\linewidth]{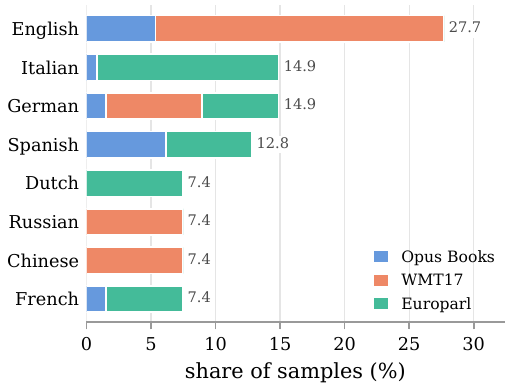}
    \caption{\textbf{Parallel corpora used.}
    Average share across models of each language from the total number of samples in our dataset, by source corpus: Opus Books~\citep{opus_books}, WMT17~\citep{WMT17} and Europarl~\citep{koehn2005europarl}. 
    }
    \label{fig:language-balance}
\end{figure}

The number of samples after filtering depends on exact tokenization. 
Fig.~\ref{fig:language-balance} shows the samples taken from each corpus.

\paragraph{Preprocessing.}
We filtered sentences to contain between 128 and 256 tokens, avoiding sentences with 75\% token overlap (approximate duplicates).
For all experiments except the representation similarity results from Fig.~\ref{fig:k-k-sim}b, we used the \emph{first} 128 tokens of each sentence. This ensures that we use the same positional encodings for every sentence and compare the same $k$ values across translations, but has the drawback of cutting some sentences at an arbitrary point.
For Fig.~\ref{fig:k-k-sim}b, we describe the preprocessing pipeline in Sec.~\ref{app:pipelines-frequency-similarity}.

\section{Effective translational invariance}
\label{app:translational-invariance}

\begin{figure}[H]
    \centering
    \includegraphics[width=\linewidth]{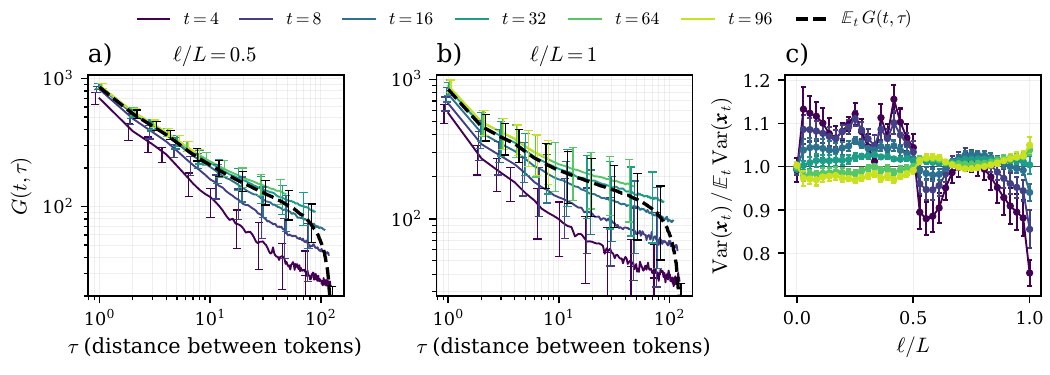}
    \caption{\textbf{Asymptotic translational invariance.}
    Panels a and b show the unnormalized two-point correlation from Eq.~\ref{app-eq:G-t-tau} as a function of $\tau$ for different values of $t$, for the central and last layers of Qwen3-8b. 
    As $t$ increases, the gap between the curves closes, indicating that the dependence on $t$ asymptotically vanishes.
    Panel c shows, for every layer, the variance of the activations at position $t$, $\mathrm{Var}(\boldsymbol{x}_t)$, divided by its average over positions, $\mathbb{E}_t\,\mathrm{Var}(\boldsymbol{x}_t)$, with one curve per value of $t$ as in panels a and b. The ratio approaches $1$ as $t$ increases. Error bars show the standard deviation over the eight languages.
    }
    \label{fig:translational-invariance}
\end{figure}

Panels a and b of Fig.~\ref{fig:translational-invariance} show the unnormalized scalar product between activations separated at distance $\tau$
\begin{equation}
    G(t,\tau) = \mathbb{E}_{\text{data}}\;\boldsymbol{x}_t \cdot \boldsymbol{x}_{t+\tau},
    \label{app-eq:G-t-tau}
\end{equation}
averaged over corpora, for different values of initial time $t$, showing that the curves tend to collapse as $t\gg 1$. This means that for long sentences, the averaged linear correlations tend to become approximately translationally invariant.
Panel c in Fig.~\ref{fig:translational-invariance} shows that, for all layers, the variance at position $t$ converges to its average over positions as $t$ increases.

\section{$a$-Scaling}
\label{app:a-scaling}

\subsection{Scaling of the unnormalized two-point correlation $G^a(\tau)$}
\label{app:G-scaling}

Under translational invariance, using Eq.~\ref{eq:coarse-graining},
\begin{equation}
    G^a(\tau) = \frac{1}{a^2} \sum_{j,j'=0}^{a-1} G(a\tau+j'-j),
\end{equation}
Where $G(\tau) \equiv G^{a=1}(\tau)$. Inserting a power law dependence $G(\tau) = g |\tau|^{-\alpha}$ and going to the continuum limit using $j = au$ and $j'=av$,
\begin{equation}
    G^a(\tau) \approx g a^{-\alpha} \int_0^1\int_0^1 d u dv |\tau+v-u|^{-\alpha}.
\end{equation}
So we have 

\begin{equation}
    G^a(\tau) \sim a^{-\alpha},
    \label{eq:G^a-scaling}
\end{equation}
and, for $\tau \gg 1$, $G^a(\tau) \sim (a\tau)^{-\alpha}$.

\subsection{Scaling of the variance}
\label{app:var-scaling}

Using Eq.~\ref{eq:coarse-graining}, the squared norm of $\boldsymbol{x}_t^a$ written in terms of the microscopic variables $\boldsymbol{x}_t \equiv \boldsymbol{x}_t^{a=1}$ is

\begin{equation}
    \boldsymbol{x}^a_t \cdot \boldsymbol{x}^a_t =
    \frac{1}{a^2} 
    \sum_{j=0}^{a-1} \sum_{j'=0}^{a-1}
    \boldsymbol{x}_{a t+j} \cdot \boldsymbol{x}_{a t + j'}.
\end{equation}
If we define
\begin{equation}
    G(s,\tau) = \mathbb{E}_{\text{data}}  \;
    \boldsymbol{x}_s \cdot \boldsymbol{x}_{s+\tau},
\end{equation}
then 
\begin{equation}
    \mathbb{E}_\text{data} \;
    \boldsymbol{x}_{a t+j} \cdot \boldsymbol{x}_{a t + j'} = 
    G(at+j,j'-j),
\end{equation}
and therefore, the variance of $\boldsymbol{x}_t^a$ is
\begin{equation}
\mathbb{E}_{\text{data}} \;
        \boldsymbol{x}^a_t \cdot \boldsymbol{x}^a_t = \frac{1}{a^2}
        \sum_{j,j'=0}^{a-1} G (a t+j,j'-j).
\label{eq:two-point-variance-exact}
\end{equation}
If the system is approximately translationally invariant along the token axis (see Sec.~\ref{app:translational-invariance}), the correlations do not depend on the value of $s$, and only depend on the distance $\tau$ between tokens:
\begin{equation}
    G(s,\tau) = G(\tau).
\end{equation}
Then, the dependence on $at+j$ disappears, and we get 

\begin{equation}
        \begin{split}
        \mathbb{E}_{\text{data}} \;
        \boldsymbol{x}^a_t \cdot \boldsymbol{x}^a_t &= \frac{1}{a^2}
        \sum_{j,j'=0}^{a-1} G(j'-j) \\
        &=\frac{1}{a^2}\bigg ( 
        a G(0) + 2\sum_{\tau=1}^{a-1} (a-\tau) G(\tau)
        \bigg ).
        \end{split}
\label{eq:two-point-variance-TI}
\end{equation}

\subsection{Inserting a power-law decay of $G(\tau)$}
\label{app:two-point-variance-power-law}
Using $G(\tau) \approx g \tau^{-\alpha}$ with $\alpha \in (0,1)$ and $\tau \geq 1$ for representations at their original $a=1$ resolution (see Fig.~\ref{fig:collapse}), Eq.~\ref{eq:two-point-variance-TI} becomes

\begin{equation}
    \mathbb{E}_{\text{data}} \;
    \boldsymbol{x}^a_t \cdot \boldsymbol{x}^a_t = 
    \frac{G(0)}{a} + \frac{2g}{a^2} \sum_{\tau=1}^{a-1}(a-\tau)\tau^{-\alpha}.
\end{equation}
Using the generalized Harmonic numbers 
\begin{equation}
    H_n^{(s)}=\sum_{r=1}^nr^{-s},
\end{equation}
the exact finite-$a$ result for the variance is 

\begin{equation}
\mathbb{E}_{\text{data}} \;
    \boldsymbol{x}^a_t \cdot \boldsymbol{x}^a_t = 
    \frac{G(0)}{a} + \frac{2g}{a^2} 
    \bigg( 
    a H_{a-1}^{(\alpha)}
    -H_{a-1}^{(\alpha-1)}
    \bigg ).
\end{equation}

The generalized harmonic numbers can be written in terms of zeta functions,
\begin{equation}
H_{a-1}^{(s)}=\zeta(s)-\zeta(s,a),
\end{equation}
where $\zeta(s)$ is Riemann zeta function, and $\zeta(s,a)$ is Hurwitz zeta function, which can be used to perform asymptotic expansions in the large $a$ limit. Such expansions give

\begin{equation}
    \mathbb{E}_{\text{data}} \;
    \boldsymbol{x}^a_t \cdot \boldsymbol{x}^a_t 
    \approx 
    A a^{-\alpha}
    + B a^{-1}
    +\mathcal{O}(a^{-2}),
    \label{eq:variance-discrete-zetas}
\end{equation}
with 

\begin{equation}
    A = \frac{2g}{(1-\alpha)(2-\alpha)},
\end{equation}
and

\begin{equation}
    B = G(0) + 2 g \zeta(\alpha).
    \label{eq:B-discrete}
\end{equation}

\section{Collapse of correlation functions}
\label{app:collapse-gemma-apertus}

Figure~\ref{fig:collapse} shows $C^a(\tau)$ for Qwen3-8B.
To reduce the influence of sentence
beginnings, we compute $C^{a=1}(\tau)$ by averaging over pairs of token
positions $(t,t+\tau)$ with $t\geq 8$, using zero-based indexing.
For $a>1$, we apply the same cutoff in original token coordinates.
For the central layer, we fit Eq.~\ref{eq:universal-C} to the language-averaged $C^{a=1}(\tau)$ by minimizing squared residuals in log space over positive values at lags $1\leq\tau\leq80$. The sole free parameter is
$\alpha\in(0,1)$, which also determines the amplitude. 
At the last layer, we fit the same curve over the same lag window by linear least squares in $\log\tau$ and $\log C^{a=1}(\tau)$, with a free intercept and slope.
This same fitting scheme was used for all layers in Fig.~\ref{fig:k-k-sim}a.

\begin{figure}[H]
    \centering
    \includegraphics[width=\linewidth]{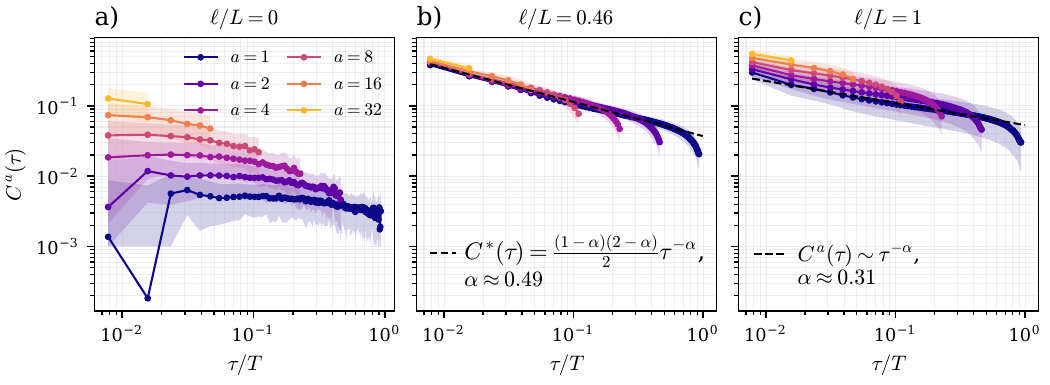}
    \caption{Reproduction of Fig.~\ref{fig:collapse} for Gemma3-12b}
    \label{fig:collapse-gemma}
\end{figure}

\begin{figure}[H]
    \centering
    \includegraphics[width=\linewidth]{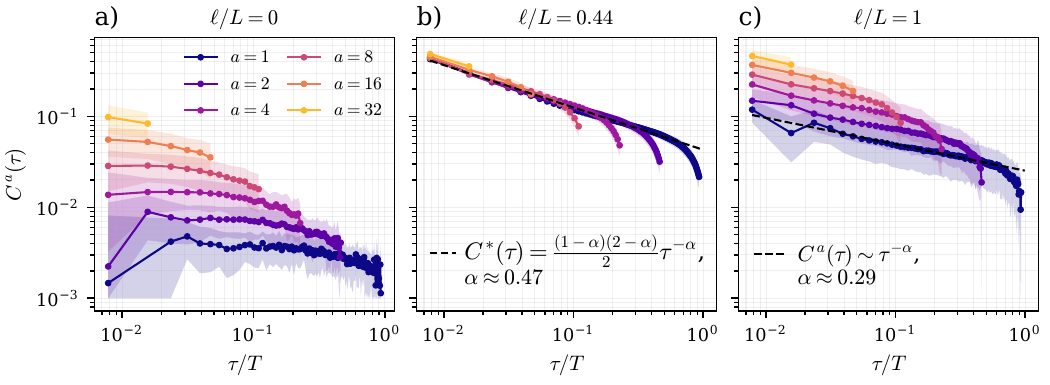}
    \caption{Reproduction of Fig.~\ref{fig:collapse} for Apertus-8b}
    \label{fig:collapse-apertus}
\end{figure}

Fig.~\ref{fig:collapse-gemma} and~\ref{fig:collapse-apertus} we show that the results are reproduced by Gemma3-12b and Apertus-8b, respectively. 

\section{Power spectra}
\label{app:power-spectra}

\subsection{Power-law fits}
Power-law fits were performed with a linear fit to $\log{f(k)} = -\gamma \log{k} + constant$, in the range $k_{min}=1 \leq k \leq k_{max}$, with $k_{max}$ the largest mode with frequency $\omega_k = \pi k/T < 1$, i.e. $k_{max} = \lfloor T/\pi \rfloor = 40$ for $T=128$, the same at every layer. The fit is performed on the language-averaged $f(k)$, and the same range is used for the per-language fits that determine the error bars.
Fig.~\ref{fig:power-spectra-by-depth} shows these fits at the embedding, central and last layers.

\subsection{Asymptotic scaling relation}
\label{app:asymptotic-scaling-relation-k}

In a translationally invariant one-dimensional system with an even covariance, the discrete Wiener-Khinchin relation is 

\begin{equation}
    \begin{split}
        S(\omega) &= \sum_{\tau=-\infty}^\infty G(\tau) e^{-i\omega \tau}\\
        &= G(0) + 2 \sum_{\tau=1}^\infty G(\tau) \cos{(\omega \tau)}.
    \end{split}
\label{eq:app-wiener-khinchin}
\end{equation}
Introducing a power-law decaying two-point correlator $G(\tau)= g \tau^{-\alpha}$,

\begin{equation}
    S(\omega) = G(0)+2g\sum_{\tau=1}^\infty \frac{\cos{(\omega \tau)}}{\tau^{\alpha}}.
\end{equation}
Now we write

\begin{equation}
    \sum_{\tau=1}^\infty \frac{\cos{(\omega \tau)}}{\tau^{\alpha}} = Re\; Li_\alpha(e^{i \omega}),
\end{equation}
where $Li_\alpha$ is the standard polylogarithm function, which allows to use the identity 

\begin{equation}
    Li_\alpha(e^\mu) = \Gamma(1-\alpha) (-\mu)^{\alpha-1}
    +
    \sum_{n=0}^\infty \zeta(\alpha-n) \frac{\mu^n}{n!}.
\end{equation}
Taking $\mu = i\omega$, focusing on the real part of the whole expression, we can write the asymptotic expansion in $\omega \ll 1$,

\begin{equation}
    S(\omega) = B + Q \omega^{- (1-\alpha)} + \mathcal{O}(\omega^2),
    \label{eq:app-S(omega)-asymp}
\end{equation}
where, 

\begin{equation}
    B = G(0) + 2 g \zeta(\alpha),
\end{equation}
and
\begin{equation}
    Q = 2 g \Gamma (1-\alpha) \sin{(\frac{\pi \alpha}{2})}.
\end{equation}
Thus, Eq.~\ref{eq:app-S(omega)-asymp} shows that only when 
\begin{equation}
    Q \omega^{-(1-\alpha)} \gg |B|
\end{equation}
the constant term can be neglected and one gets the constraint 

\begin{equation}
    \alpha + \gamma = 1.
\end{equation}

\subsection{Training dynamics control}
\label{app:training-dynamics-control}
\begin{figure}[H]
    \centering
    \includegraphics[width=\linewidth]{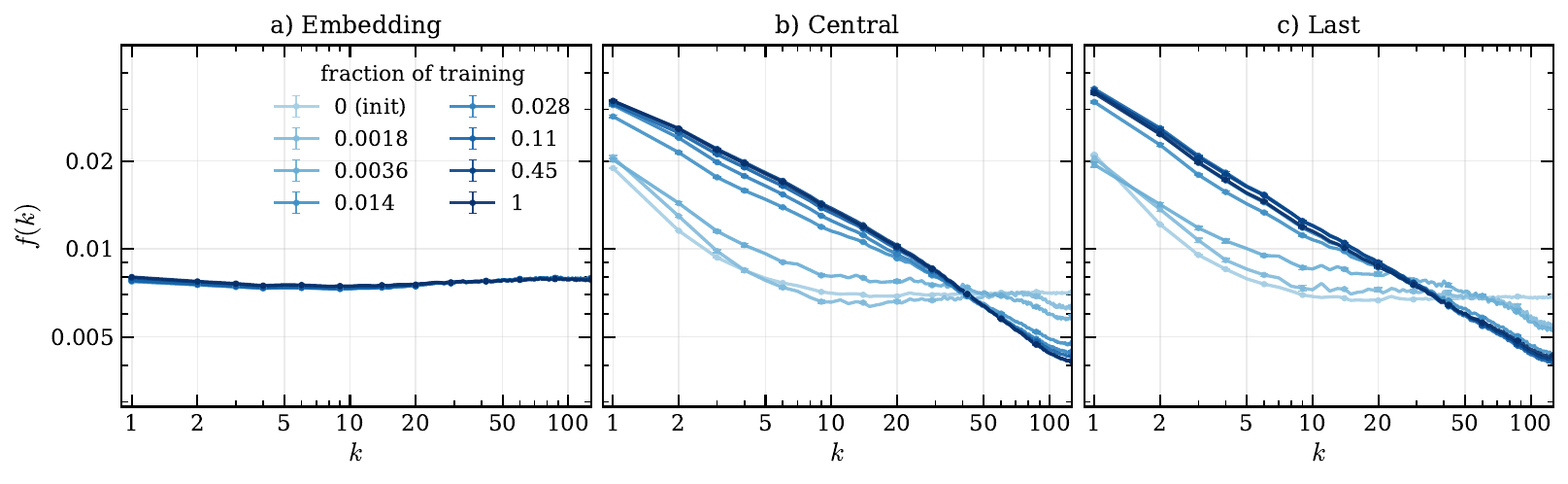}
    \caption{\textbf{Power spectra during training.} Power spectra of Pythia-6.9b through training, using the English sentences from Opus Books.}
    \label{fig:dynamics-pythia}
\end{figure}

Fig.~\ref{fig:dynamics-pythia} shows the power spectra of different training checkpoints of Pythia-6.9b~\citep{Biderman2023Pythia}. 
Notably, the layer 0 power spectrum barely changes throughout training. Instead, for the central and last layers we observe that the power-law decay of $f(k)$ develops during training and is absent at initialization.

We also checked that the collapse of correlations at different resolution values from Fig~\ref{fig:collapse}b is not present at any depth for a randomly initialized Qwen3-8B (not shown here). 

\section{Similarity in frequency space}
\label{app:pipelines-frequency-similarity}

\begin{figure}[H]
    \centering
    \includegraphics[width=0.5\linewidth]{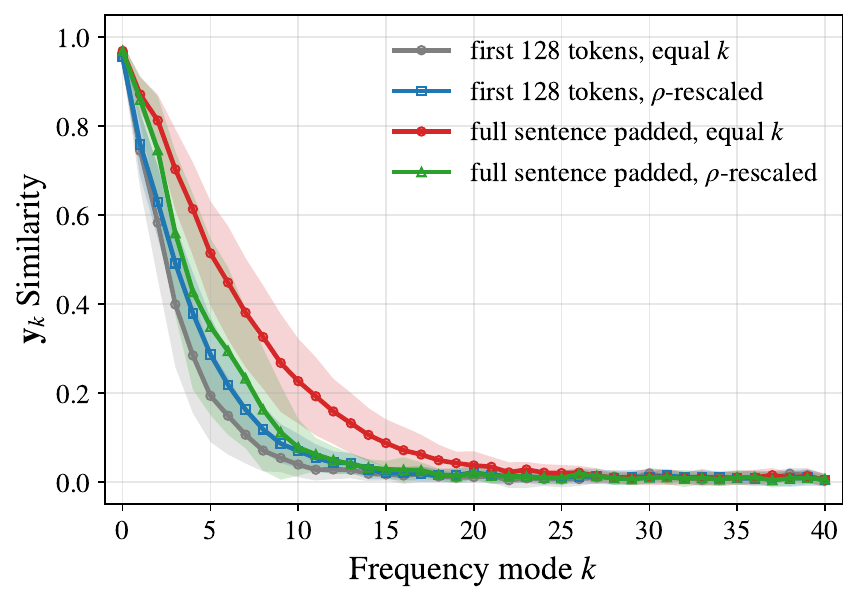}
    \caption{\textbf{Different preprocessing pipelines for representation similarity in frequency space.}
    Mean similarity between frequency modes $\mathbf{y}_k$ across three models and seven language pairs, using four different preprocessing pipelines described in Sec.~\ref{app:pipelines-frequency-similarity}.
    Shaded bands indicate one standard deviation across the 21 combinations. Full-sentence transforms with equal-mode indices yield the strongest similarity and are used in Fig.~\ref{fig:k-k-sim}b.}
    \label{fig:app-comparison-pipelines-k-sim}
\end{figure}

In Fig.~\ref{fig:k-k-sim}b we compare frequency modes between two different languages, and different languages have different token lengths. In some language pairs like Russian-English, we observe that the ratio of average token lengths, $\mathbb{E} \; T_\text{ru} \;/ \; \mathbb{E}\; T_\text{en}$, is between 1.3 and 1.6, depending on the tokenizer. 
Thus, using the first 128 tokens of each language can underestimate the representation similarity between equal-$k$ modes, since information is spread differently across each language, and the first 128 tokens can cover different fractions of the two translations.
The signal strength can be improved by comparing mode $k$ in English with mode $k/\rho$ in Russian (and similar rescalings for all language pairs), as shown in Fig.\ref{fig:app-comparison-pipelines-k-sim}. 

We found that the strongest signal between equal-$k$ modes is obtained by first cosine-transforming each sentence individually, and then zero-padding the frequency coefficients to the shared max length $T_{\text{max}}=256$. 
We compute similarity only for \(0\leq k<128\), since every sentence has at least 128 tokens and therefore contributes a genuine coefficient at each of these modes. 

\subsection{Comparison with other metrics}
\label{app:k-k-similarities}
In this Appendix we reproduce our results from Fig.~\ref{fig:k-k-sim}b with other popular metrics in the literature of representation similarity. 

\begin{figure}[H]
    \centering
    \includegraphics[width=\linewidth]{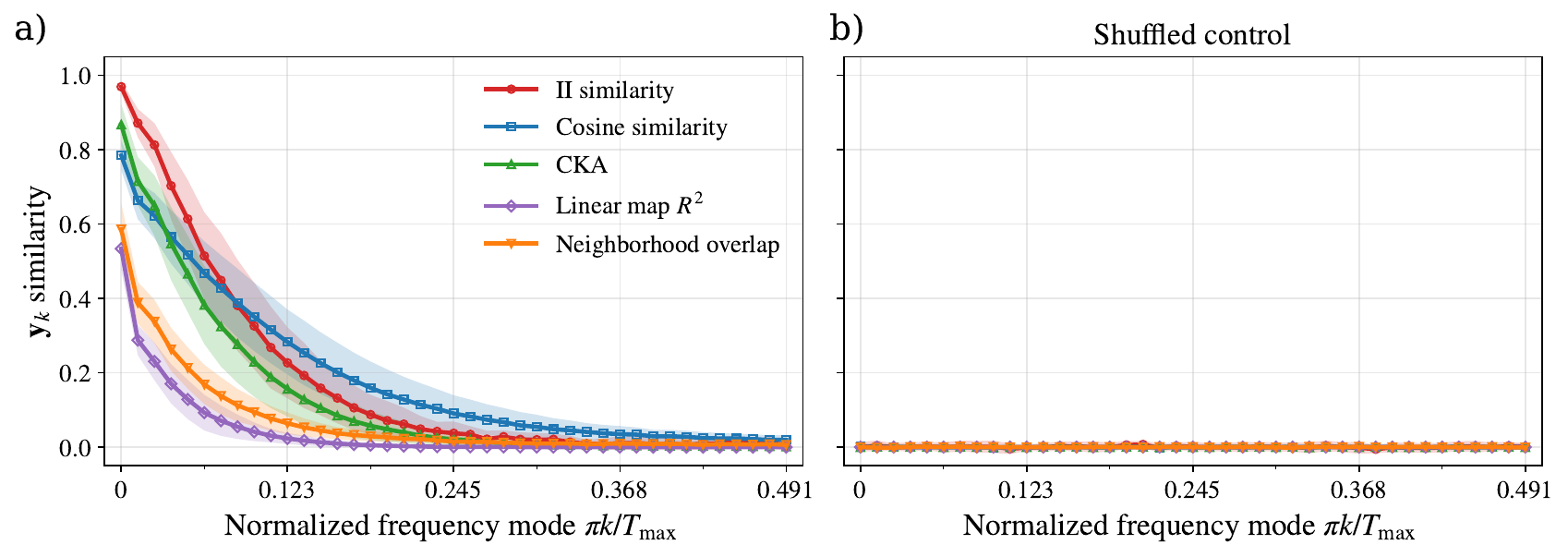}
    \caption{\textbf{Other common metrics for representation similarity in frequency space.}
    Panel a): Representation similarity between equal-$k$ modes $\mathbf{y}_k$ measured with different metrics as described in Sec.~\ref{app:k-k-similarities}, using the same data as Fig.~\ref{fig:k-k-sim}b. Panel b) same computations performed after batch-shuffling one of the languages in each pair.
    Shaded areas correspond to one standard deviation across language pairs and LLMs. 
    }
    \label{fig:app-k-k-similarities}
    \label{fig:non-informative-control}
\end{figure}

Fig.~\ref{fig:app-k-k-similarities} shows the representation similarity between equal-$k$ modes according to Eq.~\ref{eq:Similarity} (same as in Fig.~\ref{fig:k-k-sim}b, for reference), cosine similarity, CKA~\citep{CKA}, the (symmetrized) $R^2$ coefficient of a linear mapping, and the Neighborhood Overlap used in~\citet{platonic}.

For each mode \(k\), let $A$ and $B$ be the two languages involved in the translation. We compute each metric separately for each model and language pair.

\paragraph{Cosine similarity.}
We average the cosine between the coefficient vectors of each
translation pair,
\begin{equation}
\mathrm{Cosine}(k) =
\mathbb{E}_{\text{data}}\!\left[
\frac{\mathbf{y}_k^A \cdot \mathbf{y}_k^B}
{\|\mathbf{y}_k^A\|\,\|\mathbf{y}_k^B\|}
\right].
\end{equation}

\paragraph{Centered kernel alignment (CKA).}
For each mode $k$, we compute the dot product between the coefficient
vectors of each pair of sentences $i$ and $j$ within each language,
giving Gram matrices $K^A$ and $K^B$ with entries
$K^A_{ij}=\mathbf{y}_{k,i}^A\cdot\mathbf{y}_{k,j}^A$ and analogously
for $K^B$. Since the coefficient vectors are centered across sentences,
the biased HSIC estimator can be written as
\begin{equation}
H_b(K^A,K^B)=
\frac{1}{(N_s-1)^2}
\operatorname{Tr}(K^A K^B)
=
\frac{1}{(N_s-1)^2}
\sum_{i,j=1}^{N_s} K^A_{ij}K^B_{ij},
\end{equation}
with $N_s$ the number of samples.
Let $\widetilde K^A$ and $\widetilde K^B$ be the same matrices with
their diagonals set to zero, and let $\mathbf{1}$ be the vector of
$N_s$ ones. The unbiased estimator is
\begin{equation}
\begin{aligned}
H_u(K^A,K^B)=\frac{1}{N_s(N_s-3)}
\bigg[&
\operatorname{tr}(\widetilde K^A\widetilde K^B)\\
&+\frac{(\mathbf{1}^{\top}\widetilde K^A\mathbf{1})
        (\mathbf{1}^{\top}\widetilde K^B\mathbf{1})}
       {(N_s-1)(N_s-2)}\\
&-\frac{2\,\mathbf{1}^{\top}\widetilde K^A\widetilde K^B\mathbf{1}}
        {N_s-2}
\bigg].
\end{aligned}
\end{equation}
We use the unbiased estimator to compute
\begin{equation}
\mathrm{CKA}(k)=
\frac{H_u(K^A,K^B)}
{\sqrt{H_u(K^A,K^A)\,H_u(K^B,K^B)}}.
\end{equation}
The numerator measures how strongly the dot products between sentences
in one language agree with those between their translations. The
denominator normalizes the score by applying the same estimator to
each language's Gram matrix paired with itself.

\paragraph{Linear prediction.}
We fit a Ridge map from $\mathbf{y}_k^A$ to $\mathbf{y}_k^B$ using
nested five-fold cross-validation over translation pairs. This corresponds to splitting the translation pairs into five folds and holding out each fold in turn for testing. Within the remaining four folds, we run a separate five-fold cross-validation to select the penalty strength. We then refit the map on all four training folds with the selected penalty and evaluate it on the held-out fold.
We center both languages using training-fold means. The penalty grid is $\{10^{-3},10^{-2},\ldots,10^4\}$ times the mean squared norm of the centered training inputs. 
Pooling errors over outer test folds $f$, we compute
\begin{equation}
R^2_{A\to B}(k)=1-
\frac{\sum_f\sum_{i\in f}
\|\mathbf{y}_{k,i}^B-\widehat{\mathbf{y}}_{k,i}^{B}\|^2}
{\sum_f\sum_{i\in f}
\|\mathbf{y}_{k,i}^B-\overline{\mathbf{y}}_{k,\mathrm{train}(f)}^B\|^2}.
\end{equation}
Here $\widehat{\mathbf{y}}_{k,i}^{B}$ is the held-out prediction, $i$ indexes translation pairs, and
$\overline{\mathbf{y}}_{k,\mathrm{train}(f)}^B$ is the target mean on
the corresponding training fold. We average $R^2$ over both directions.

\paragraph{Neighborhood Overlap.}
Let $\mathcal{N}_{10}^A(i)$ and $\mathcal{N}_{10}^B(i)$ be the sets
of the ten nearest neighbors of sentence $i$ in the two languages.
We compute the mean overlap
$N_s^{-1}\sum_i |\mathcal{N}_{10}^A(i)\cap\mathcal{N}_{10}^B(i)|/10$
and subtract the overlap obtained after shuffling the sentence order
in language $B$.

\paragraph{Non-informative control.}
\label{app:non-informative-control}

If, in the same setup of Fig.~\ref{fig:k-k-sim}b, one breaks the alignment between translations by simply batch-shuffling one of the datasets, similarity consistently drops to near zero values across frequencies (see Fig.~\ref{fig:non-informative-control}b), confirming that the results from the main text depend on the correspondence between translation pairs.

\end{document}